\documentclass[11pt]{article}

\usepackage[final,nohyperref]{acl}

\usepackage{latexsym}
\usepackage[T2A,T1]{fontenc}
\usepackage[utf8]{inputenc}
\usepackage{times}
\usepackage{inconsolata}
\newcommand{\tj}[1]{{\fontencoding{T2A}\fontfamily{cmr}\selectfont #1}}
\DeclareUnicodeCharacter{04E2}{\={\CYRI}}
\DeclareUnicodeCharacter{04E3}{\={\cyri}}
\DeclareUnicodeCharacter{04EE}{\={\CYRU}}
\DeclareUnicodeCharacter{04EF}{\={\cyru}}
\usepackage{microtype}
\usepackage{graphicx}
\usepackage{booktabs}
\usepackage{enumitem}
\setlist{nosep,leftmargin=*}

\newcommand{\ModelName}{Orpheus-Tajik-TTS}
\newcommand{\HFRepo}{SaidzodaEng/orpheus-tajik-tts}
\newcommand{\PremUtts}{15,130}
\newcommand{\PremSpk}{60}
\newcommand{\TrUtts}{3,625}
\newcommand{\TrHours}{5.79}
\newcommand{\TrDurMed}{5.0}
\newcommand{\TrDurMax}{15.0}
\newcommand{\TrWordsMed}{16}
\newcommand{\TrUttsSpkFour}{2,926}
\newcommand{\TrHoursSpkFour}{4.25}

\newcommand{\FlSent}{319}

\newcommand{\TrWordsMax}{59}

\newcommand{\TrWpsMed}{2.6}
\newcommand{\TrWpsMax}{16.6}
\newcommand{\TrFastClips}{438}
\newcommand{\TrFastPct}{12.1}

\newcommand{\HoWer}{62.53}

\newcommand{\HoWerLo}{59.79}
\newcommand{\HoWerHi}{65.26}

\newcommand{\RealWer}{11.10}

\newcommand{\RealN}{600}

\newcommand{\EpOneWer}{19.70}
\newcommand{\EpOneCer}{14.96}
\newcommand{\EpOneN}{20}
\newcommand{\EpOneWords}{264}
\newcommand{\EpOneErr}{52}
\newcommand{\EpOneLossFirst}{5.63}
\newcommand{\EpOneLossMean}{4.16}
\newcommand{\EpOneLossLast}{3.66}

\newcommand{\EpTwoWer}{16.67}
\newcommand{\EpTwoCer}{11.10}
\newcommand{\EpTwoN}{20}
\newcommand{\EpTwoWords}{264}
\newcommand{\EpTwoErr}{44}
\newcommand{\EpTwoLossFirst}{3.30}
\newcommand{\EpTwoLossMean}{3.45}
\newcommand{\EpTwoLossLast}{3.54}

\newcommand{\EpThreeWer}{18.94}
\newcommand{\EpThreeCer}{13.13}
\newcommand{\EpThreeN}{20}
\newcommand{\EpThreeWords}{264}
\newcommand{\EpThreeErr}{50}
\newcommand{\EpThreeLossFirst}{1.65}
\newcommand{\EpThreeLossMean}{2.29}
\newcommand{\EpThreeLossLast}{3.56}

\newcommand{\EpFourWer}{18.00}
\newcommand{\EpFourCer}{12.08}
\newcommand{\EpFourN}{19}
\newcommand{\EpFourWords}{250}
\newcommand{\EpFourErr}{45}
\newcommand{\EpFourLossFirst}{0.35}
\newcommand{\EpFourLossMean}{1.40}
\newcommand{\EpFourLossLast}{3.65}

\newcommand{\EpFiveWer}{19.43}
\newcommand{\EpFiveCer}{14.13}
\newcommand{\EpFiveN}{19}
\newcommand{\EpFiveWords}{247}
\newcommand{\EpFiveErr}{48}
\newcommand{\EpFiveLossFirst}{0.43}
\newcommand{\EpFiveLossMean}{0.97}
\newcommand{\EpFiveLossLast}{3.82}

\newcommand{\EpSixWer}{18.58}
\newcommand{\EpSixCer}{13.10}
\newcommand{\EpSixN}{19}
\newcommand{\EpSixWords}{253}
\newcommand{\EpSixErr}{47}
\newcommand{\EpSixLossFirst}{0.47}
\newcommand{\EpSixLossMean}{0.76}
\newcommand{\EpSixLossLast}{3.98}

\newcommand{\EpSevenWer}{23.11}
\newcommand{\EpSevenCer}{14.89}
\newcommand{\EpSevenN}{20}
\newcommand{\EpSevenWords}{264}
\newcommand{\EpSevenErr}{61}
\newcommand{\EpSevenLossFirst}{0.58}
\newcommand{\EpSevenLossMean}{0.64}
\newcommand{\EpSevenLossLast}{3.98}

\newcommand{\EpEightWer}{15.91}
\newcommand{\EpEightCer}{6.99}
\newcommand{\EpEightN}{20}
\newcommand{\EpEightWords}{264}
\newcommand{\EpEightErr}{42}
\newcommand{\EpEightLossFirst}{0.05}
\newcommand{\EpEightLossMean}{0.57}
\newcommand{\EpEightLossLast}{4.01}

\newcommand{\ChainMin}{15.91}
\newcommand{\ChainMax}{23.11}
\newcommand{\SweepRuns}{28}

\newcommand{\SpkFourMin}{16.67}
\newcommand{\SpkFourMax}{28.07}
\newcommand{\MoneMin}{19.13}

\newcommand{\MbMin}{27.83}
\newcommand{\MbMax}{41.74}
\newcommand{\McMin}{26.09}
\newcommand{\McMax}{42.45}
\newcommand{\SpkFourFirst}{20.18}
\newcommand{\MbFirst}{31.30}
\newcommand{\MoneN}{10}
\newcommand{\MbOneN}{10}
\newcommand{\SpkFourN}{10}

\title{Fine-Tuning Orpheus-3B for Tajik Speech Synthesis}

\author{Tohir Saidzoda \and Madina Abdusalomzoda \and Akhrorkhon Ikromov \and Abubakr Abdullozoda \\
  Saidzoda AI Lab, Saidzoda Engineering Company, Dushanbe, Tajikistan \\
  \texttt{tohir@saidzoda.com}}

\usepackage{fancyhdr}
\fancypagestyle{plain}{\fancyhf{}\fancyhead[L]{\small\textbf{Saidzoda AI Lab}}\fancyfoot[C]{\thepage}}
\begin{document}
\maketitle
\thispagestyle{plain}

\begin{abstract}
We present \ModelName{}, a Tajik text-to-speech model obtained by fully fine-tuning Orpheus-3B, an open speech model that combines a Llama-3 language model with the SNAC audio codec.
The model is trained on \TrHours{} hours of read speech from one Tajik narrator, following the new-language recipe of the Orpheus authors.
We describe a sweep of \SweepRuns{} training runs covering repeated single-epoch continuation, a second voice, and joint training on several voices.
Intelligibility is measured by synthesising text and transcribing it with a Tajik Whisper model.
On training sentences of the narrator, the released checkpoint reaches \EpEightWer{}\% word error rate (WER) and \EpEightCer{}\% character error rate; on held-out sentences of the FLEURS Tajik test set it reaches \HoWer{}\% WER, against \RealWer{}\% for the real recordings.
In a small test of joint training on several voices, starting from the single-voice model gave a lower error rate in the first run than starting from the base model, and a check of the training data found clips whose speaking rate indicates that the transcript does not match the audio.
The model is released under the Apache-2.0 licence with gated access.

\end{abstract}

\section{Introduction}

Tajik is written in a Cyrillic alphabet with six letters that Russian does not have, and few open speech synthesis models support it.
Speech models that treat synthesis as language modelling over audio codec tokens can be adapted to a new language with a few hours of transcribed speech \citep{wang2023valle,anastassiou2024seedtts}.
Orpheus-3B \citep{canopy2025orpheus} is such a model with open weights: a Llama-3 language model \citep{grattafiori2024llama3} whose vocabulary is extended with tokens of the SNAC codec \citep{siuzdak2024snac}.
Its authors describe a recipe for adding a language by fine-tuning on transcribed speech of one speaker.

This report applies that recipe to Tajik.
Our contributions are:
\begin{enumerate}
\item \ModelName{}, an open Tajik synthesis model in one voice, trained on \TrHours{} hours of read speech (Section~\ref{sec:setup}).
\item A sweep of \SweepRuns{} training runs: an eight-run continuation chain for the released voice, a second voice, and joint training on several voices from two starting points (Section~\ref{sec:results}).
\item An intelligibility evaluation by speech recognition, on training sentences and on the held-out FLEURS Tajik test set \citep{conneau2022fleurs}, with the real recordings scored by the same recogniser as a reference.
\item Practical observations for low-resource synthesis, including a speaking-rate check of the training data that finds transcripts which do not match their audio (Section~\ref{sec:discussion}).
\end{enumerate}

\section{Related Work}

\paragraph{Codec language models for speech synthesis.}
VALL-E treated synthesis as language modelling over neural codec tokens \citep{wang2023valle}; Seed-TTS and CosyVoice~2 scaled the approach and combined it with large text models \citep{anastassiou2024seedtts,du2024cosyvoice2}.
Orpheus-3B places SNAC tokens, which code audio at three time scales \citep{siuzdak2024snac}, directly in the vocabulary of a Llama-3 model \citep{grattafiori2024llama3,canopy2025orpheus}.

\paragraph{Tajik speech synthesis.}
Earlier Tajik work built synthesis from syllable units \citep{khudoyberdiev2020tajik}.
The MMS project released synthesis models for over a thousand languages, Tajik among them \citep{pratap2023mms}.
Closest to our work, re-skill released an Orpheus-3B model fine-tuned on about 35 hours of Tajik audio \citep{reskill2025orpheustj}; no evaluation scores are reported for it.
We do not compare against these systems in this report.

\paragraph{Scoring synthesis with recognition.}
Transcribing synthetic speech with a recogniser and computing WER is a common intelligibility measure \citep{anastassiou2024seedtts}; we use a Whisper model \citep{radford2022whisper} fine-tuned on Tajik.

\section{Data and Training}
\label{sec:setup}

\paragraph{Data.}
Training uses the premium part of our diarised Tajik read-speech corpus (\PremUtts{} clips, \PremSpk{} speaker clusters).
The released voice is cluster~8: \TrUtts{} clips, \TrHours{} hours, median \TrDurMed{} seconds and at most \TrDurMax{} seconds per clip, median \TrWordsMed{} and at most \TrWordsMax{} words.
A second voice, cluster~4, has \TrUttsSpkFour{} clips (\TrHoursSpkFour{} hours).
Audio is tokenised with SNAC at 24~kHz with a port of the authors' public data preparation notebook; for the multi-voice runs, each transcript is prefixed with a voice tag.

\paragraph{Training.}
All weights are fine-tuned with the public Orpheus fine-tuning code: one epoch per run, batch size 1, learning rate $5\times10^{-5}$ with linear decay, bf16 precision, on one H100 GPU.
Longer training is obtained by chaining runs, each starting from the final checkpoint of the previous one.
The released model is the eighth run of such a chain on cluster~8.

\section{Evaluation}
\label{sec:eval}

\paragraph{Judge.}
Audio is transcribed by our fine-tuned Whisper large-v3 for Tajik with greedy decoding. References and transcripts are lower-cased, punctuation is removed and \tj{ё} is folded to \tj{е} before computing WER and CER.

\paragraph{Training sentences.}
During the sweep, each checkpoint synthesised the first twenty transcripts of its voice in the training manifest, once each; the second-voice runs used ten transcripts, and the multi-voice runs used ten transcripts taken in turn from different voices. Sampling uses temperature 0.7 and top-$p$ 0.95.
These sentences are part of the training data, so this measure reflects how well the model reproduces material it has learned.

\paragraph{Held-out sentences.}
For the released model we also synthesised the \FlSent{} distinct sentences of the FLEURS Tajik test set, none of which occur in the training corpus, with the same settings and a limit of 4,096 generated tokens, and scored the \RealN{} real FLEURS recordings with the same judge for reference.

\section{Results}
\label{sec:results}

\begin{table*}[t]\centering\small
\begin{tabular}{rrrrrrrr}
\toprule
Epoch & $n$ & WER & CER & errors/words & \multicolumn{3}{c}{Train loss: first, mean, last} \\
\midrule
1 & \EpOneN & \EpOneWer & \EpOneCer & \EpOneErr/\EpOneWords & \EpOneLossFirst & \EpOneLossMean & \EpOneLossLast \\
2 & \EpTwoN & \EpTwoWer & \EpTwoCer & \EpTwoErr/\EpTwoWords & \EpTwoLossFirst & \EpTwoLossMean & \EpTwoLossLast \\
3 & \EpThreeN & \EpThreeWer & \EpThreeCer & \EpThreeErr/\EpThreeWords & \EpThreeLossFirst & \EpThreeLossMean & \EpThreeLossLast \\
4 & \EpFourN & \EpFourWer & \EpFourCer & \EpFourErr/\EpFourWords & \EpFourLossFirst & \EpFourLossMean & \EpFourLossLast \\
5 & \EpFiveN & \EpFiveWer & \EpFiveCer & \EpFiveErr/\EpFiveWords & \EpFiveLossFirst & \EpFiveLossMean & \EpFiveLossLast \\
6 & \EpSixN & \EpSixWer & \EpSixCer & \EpSixErr/\EpSixWords & \EpSixLossFirst & \EpSixLossMean & \EpSixLossLast \\
7 & \EpSevenN & \EpSevenWer & \EpSevenCer & \EpSevenErr/\EpSevenWords & \EpSevenLossFirst & \EpSevenLossMean & \EpSevenLossLast \\
8 & \EpEightN & \EpEightWer & \EpEightCer & \EpEightErr/\EpEightWords & \EpEightLossFirst & \EpEightLossMean & \EpEightLossLast \\
\bottomrule
\end{tabular}
\caption{The single-speaker chain. Each epoch is a new one-epoch run started from the previous checkpoint. WER and CER are on the first 20 training sentences of the speaker (one sampled draw each; $n$ is lower when a synthesis failed). Epoch 8 is the released model.}
\label{tab:chain}
\end{table*}

\paragraph{Single-voice chain.}
Table~\ref{tab:chain} shows the eight runs of the chain for the released voice.
The first run from the base model reaches \EpOneWer{}\% WER on the training sentences, and continued training brings it to between \ChainMin{}\% and \ChainMax{}\% in later runs.
The final run, which we release, reaches \EpEightWer{}\% WER and \EpEightCer{}\% CER (\EpEightErr{} word errors in \EpEightWords{} words).
With twenty sentences and one sampled draw, differences of a few errors between runs are within the variation of the measurement.
The mean training loss per run falls from \EpOneLossMean{} in the first run to \EpEightLossMean{} in the eighth.

\begin{table}[t]\centering\footnotesize
\setlength{\tabcolsep}{3pt}
\begin{tabular}{llllrr}
\toprule
Run & starts from & data & voice & $n$ & WER \\
\midrule
v1 & base & tokenised & 8 & 20 & 19.70 \\
e2 & v1 & tokenised & 8 & 20 & 16.67 \\
e3 & e2 & tokenised & 8 & 20 & 18.94 \\
e4 & e3 & tokenised & 8 & 19 & 18.00 \\
e5 & e4 & tokenised & 8 & 19 & 19.43 \\
e6 & e5 & tokenised & 8 & 19 & 18.58 \\
e7 & e6 & tokenised & 8 & 20 & 23.11 \\
e8 & e7 & tokenised & 8 & 20 & 15.91 \\
s41 & base & spk4 & 4 & 10 & 20.18 \\
s42 & s41 & spk4 &  &  & no eval \\
s4b1 & s41 & spk4 & 4 & 10 & 16.67 \\
s4b2 & s4b1 & spk4 & 4 & 10 & 16.67 \\
s4b3 & s4b2 & spk4 & 4 & 9 & 23.58 \\
s4b4 & s4b3 & spk4 & 4 & 10 & 28.07 \\
m1 & e8 & multi & mixed & 10 & 19.13 \\
m2 & m1 & multi &  &  & no eval \\
mb1 & base & multi & mixed & 10 & 31.30 \\
mb2 & mb1 & multi & mixed & 10 & 41.74 \\
mb3 & mb2 & multi & mixed & 10 & 27.83 \\
mb4 & mb3 & multi & mixed & 9 & 32.32 \\
mb5 & mb4 & multi & mixed & 6 & 32.00 \\
mb6 & mb5 & multi & mixed & 4 & 36.21 \\
mc1 & m1 & multi & mixed & 9 & 28.30 \\
mc2 & mc1 & multi & mixed & 9 & 42.45 \\
mc3 & mc2 & multi & mixed & 8 & 34.02 \\
mc4 & mc3 & multi & mixed & 4 & 26.09 \\
mc5 & mc4 & multi & mixed & 4 & 40.00 \\
smoke & base & tokenised-smoke &  &  & no eval \\
\bottomrule
\end{tabular}
\caption{All runs of the sweep. Data: tokenised training set (``tokenised'' is the single-speaker set). Each run was scored on training sentences of its own voice or voices; $n$ and the sentences differ between groups, so rows are comparable only within a group. ``no eval'': smoke test or interrupted run.}
\label{tab:sweep}
\end{table}

\paragraph{Second voice.}
A chain trained on cluster~4 from the base model reached \SpkFourFirst{}\% WER after the first run and between \SpkFourMin{}\% and \SpkFourMax{}\% over its later runs, measured on \SpkFourN{} training sentences of that voice (Table~\ref{tab:sweep}).

\paragraph{Several voices.}
Joint training on several voices gave higher error rates on their training sentences.
Starting from the released single-voice model, the first multi-voice run reached \MoneMin{}\% WER on \MoneN{} sentences, and its continuations between \McMin{}\% and \McMax{}\%.
Starting from the base model on the same data, the first run reached \MbFirst{}\% on \MbOneN{} sentences and its continuations between \MbMin{}\% and \MbMax{}\%.
These runs were scored on ten or fewer sentences of rotating voices, and some produced audio for only four.

\paragraph{Held-out sentences.}
On the \FlSent{} held-out FLEURS sentences, the released model reaches \HoWer{}\% WER (95\% bootstrap interval \HoWerLo{} to \HoWerHi{}), while the real recordings of the same sentences reach \RealWer{}\% with the same judge.

\section{Discussion}
\label{sec:discussion}

\paragraph{Continued training.}
Chaining single-epoch runs lowered the mean training loss in every run, while the error rate on the training sentences varied between \ChainMin{}\% and \ChainMax{}\% from the second run on, without a clear trend.
A larger evaluation set and several sampled draws per sentence would be needed to tell later checkpoints apart.

\paragraph{Starting point for several voices.}
On the same multi-voice data, the first run started from the single-voice model reached \MoneMin{}\% WER against \MbFirst{}\% from the base model in this small test of \MoneN{} sentences, which suggests that a model already adapted to Tajik is the better starting point for adding voices. Later runs of both chains overlap, so this holds for the first run only.

\paragraph{Data quality.}
The narrator's median speaking rate is \TrWpsMed{} words per second, but \TrFastClips{} clips (\TrFastPct{}\%) exceed twice that rate, up to \TrWpsMax{} words per second.
Such rates indicate that the transcript does not match the audio, for example because the audio was cut, and training on such pairs can teach a model to omit words.
Filtering such clips by speaking rate before training is a simple check we recommend for diarised corpora.

\paragraph{Evaluation.}
Scores on training sentences measure how well a model reproduces learned material and are useful for comparing runs of one chain.
Held-out sentences from another domain, with real recordings scored by the same judge, give the reference for general use, and we use them as the main measure for future Tajik synthesis models.

\section{Release}

\texttt{\HFRepo} on Hugging Face hosts the model under the Apache-2.0 licence of the base model; access is granted after a short request form.
The evaluation code, the list of held-out sentences, per-sentence transcripts and the training logs of every run are available from the authors on request.

\section{Conclusion}

We fine-tuned Orpheus-3B on \TrHours{} hours of one Tajik narrator and release the result as \ModelName{}.
The model reaches \EpEightWer{}\% WER on training sentences and \HoWer{}\% on held-out FLEURS sentences.
In a sweep of \SweepRuns{} runs, the first multi-voice run started from the adapted single-voice model reached a lower error rate than one started from the base model, and the training data contains clips whose speaking rate indicates that the transcript does not match the audio.
Future work will filter the training data by speaking rate, extend training to more voices, and select checkpoints on held-out text.

\section*{Limitations}
\label{sec:limits}

\paragraph{Evaluation size.}
Checkpoints were compared on ten to twenty training sentences with one sampled draw each, so small differences between runs are not significant, and these scores do not describe performance on new text. The held-out evaluation uses one draw per sentence and a single judge, our own Whisper model.

\paragraph{No listening test.}
Intelligibility is measured by recognition only. Naturalness, speaker similarity and prosody were not rated by listeners.

\paragraph{No baselines.}
We did not score the base Orpheus model, MMS or other Tajik synthesisers on the same sentences.

\paragraph{Domain.}
The model is trained on audiobook narration, while FLEURS sentences come from encyclopaedic text and include characters that do not occur in the training transcripts.

\section*{Use of AI Assistants}

We used AI assistants (Anthropic Claude models) to write data-processing, training and analysis scripts, to search for and check references, and to draft parts of the text.
The authors designed the study and directed the training and evaluation, which AI agents carried out and logged; the authors take full responsibility for the content.
Every number in this report is generated by a script from logged files, and each reference was checked against its arXiv or DOI record or, for software, its repository.
AI assistants are not authors.

\section*{Acknowledgements}

We thank NVIDIA for access to the NVIDIA Inception programme, through which the training compute for this work was provided.

\bibliography{refs}
\bibliographystyle{acl_natbib}

\end{document}